\documentclass{adobe_research}
\usepackage{amsmath,amssymb,tabularx,enumitem}
\usepackage{algorithm,algpseudocode}
\floatname{algorithm}{Alg.}
\usepackage{listings}
\usepackage{needspace}
\usepackage{wrapfig}
\definecolor{kvNoisy}{HTML}{134B7D}
\definecolor{kvClean}{HTML}{14523E}
\definecolor{kvNear}{HTML}{873D0C}
\definecolor{kvFarNoisy}{HTML}{563581}
\definecolor{kvFarAR}{HTML}{2D7885}
\titleformat*{\paragraph}{\normalfont\bfseries}
\setcitestyle{square,comma}

\makeatletter
\let\hyper@natlinkstart\@gobble
\let\hyper@natlinkend\@empty
\let\hyper@natlinkbreak\@firstoftwo
\renewcommand{\eqref}[1]{\textup{\tagform@{\ref*{#1}}}}
\makeatother
\newcolumntype{Y}{>{\centering\arraybackslash}X}
\newcolumntype{Z}{>{\raggedright\arraybackslash}X}
\hypersetup{pdftitle={SelfBlock: Self-Block Diffusion for Sequence Modeling},pdfsubject={Technical Report},pdfauthor={Jiuxiang Gu; Wenzhuo Xu; Jing Shi; Jason Kuen}}
\title{\vphantom{Sfg}\fontsize{18.5}{22}\selectfont SelfBlock: Self-Block Diffusion for Sequence Modeling}
\author[1]{Jiuxiang Gu}
\author[2]{Wenzhuo Xu}
\author[1]{Jing Shi}
\author[1]{Jason Kuen}
\affiliation[1]{Adobe Research}
\affiliation[2]{Carnegie Mellon University}
\abstract{Block diffusion denoises tokens in parallel within each block and generates blocks in sequence. Many existing block diffusion language models condition noisy blocks on a clean prefix through dual-stream training and cache historical keys and values (KV) at each layer during generation. Self-Block Diffusion (SelfBlock) uses separate KV sources for nearby and distant history. A chunk-local context encoder processes unmasked tokens independently within each chunk, supplying KV for completed blocks in the current chunk and for the entire preceding chunk. While predicting masked tokens, the denoiser writes final-layer KV that all reader layers share when attending to distant chunks. These distant states can carry context from before the chunk that produced them. Both clean and noisy views traverse the backbone during training. Restricting clean attention to each chunk reduces the number of query--key pairs. The denoiser writes distant KV from randomly masked reference text during training, while generation reuses the KV computed just before each sampled block's final reveal. With the query, mask and other KV fixed, the upper bound on a head's response to replacing distant clean KV scales with the KV discrepancy and the attention mass on distant tokens. At a tight cache budget, SelfBlock retains more history and achieves lower held-out denoising loss, while the largest budgets favor BD3LM. These findings suggest that SelfBlock could make block diffusion more practical for long-context applications where cache memory limits how much prior text a model can retain.}
\begin{document}
\maketitle

\section{Introduction}

Autoregressive models underpin machine translation, dialogue, code generation and speech transcription~\cite{transformer,gpt3,gpt4,codex,whisper}. Standard autoregressive decoding requires a model pass for each new token, so generating long responses can be slow. To reduce latency, speculative decoding verifies several draft tokens in a single pass~\cite{speculative}. Multi-token prediction can supply these drafts by training a model to predict several future tokens from the same prefix~\cite{mtp,deepseek-v3}. The speedup depends on how many draft tokens are accepted. When acceptance is low, generation still requires many sequential verification rounds. Block diffusion offers another route to faster generation by refining token positions in parallel within each block and generating successive blocks in order~\cite{bd3lm,flare,diffusiongemma}. The model can stream completed blocks and reuse their keys and values (KV) across denoising steps. Longer outputs make this history more costly to maintain.

A block-causal mask specifies which positions are visible to each denoising block. A separate design choice is which representations supply the keys and values at those positions. In dual-stream training, a noisy block attends to its own corrupted tokens and to clean representations of all preceding blocks~\cite{bd3lm,flare}. Encoding a clean copy of the full sequence doubles the number of positions processed by the tokenwise projections and feed-forward layers, although the loss supervises only masked-token predictions in the noisy stream. The clean prefix also comes from different sources during training and generation. Training uses reference tokens, whereas generation conditions on tokens the model has already sampled. Once a block is fully revealed, errors in its tokens can still affect the denoising of later blocks. We study whether the denoiser can supply distant KV while clean encoding remains local.

Our hypothesis is that \emph{final-layer keys and values from the denoising pass may help predict masked tokens in later blocks}. Prior work has shown that sharing keys and values across attention layers reduces the memory needed to cache past tokens~\cite{cla,deepseek-v41}. One such design retains only final-layer KV for distant tokens~\cite{lastkv}. During diffusion inference, caching KV for selected positions reduces recomputation across denoising steps~\cite{dkv-cache}. Motivated by these findings, we introduce SelfBlock, which uses the same denoising pass to predict masked tokens and write the KV that later blocks read as distant history. Each cache chunk spans several diffusion blocks. A chunk-local context encoder supplies clean KV for completed blocks in the current chunk and for the entire preceding chunk. For older chunks, all reader layers share the denoiser's final-layer KV. The clean encoder can process chunks in parallel during training, while the denoiser reads previously committed history. Distant KV comes from randomly masked reference text during training and from the final denoising pass on sampled blocks during generation. To assess the value of this history, we examine how replacing distant KV affects head outputs and how shortening the prefix changes masked-token loss.

By restricting clean attention to local chunks and sharing distant KV across layers, SelfBlock processes fewer clean query--key pairs during training and fits a longer prefix into the same inference cache. We use this design to test when retaining more history helps prediction. For a fixed query, mask and nearby KV, the upper bound on a head's response to a distant cache substitution depends on the discrepancy between the two caches and the attention mass on the affected tokens. At a common context length, the dual-stream baseline has slightly lower validation loss. A separate comparison from identical starting weights also favors the clean-history variant of SelfBlock. At one tight cache budget, SelfBlock retains more of the reference prefix and achieves lower denoising loss than the dual-stream baseline. The largest budgets favor the baseline. Shortening the prefix for the same SelfBlock checkpoint raises loss on identical masked targets. We find that retaining more denoiser-written history can improve later predictions under a tight KV budget.

\section{Related Work}

\paragraph{Parallel decoding and block diffusion.} Speculative decoding uses a causal model to verify several proposed tokens in one pass~\cite{speculative}. Proposals can come from auxiliary heads or learned drafters~\cite{mtp,medusa,eagle3}, including diffusion models~\cite{dflash,tidar,uno}. Diffusion can also generate the continuation directly, sometimes in combination with causal decoding~\cite{wedlm,idlm,nemotron-diffusion}. Discrete denoisers learn to reverse token corruption~\cite{d3pm,sedd}, either by predicting the original token at a masked position~\cite{mdlm,md4,radd} or by revising provisional tokens~\cite{duo,beyond-masks}. Block diffusion refines the tokens in each active block together, conditioned on completed blocks~\cite{ssd,bd3lm}. This form of parallelism admits different backbones and pretraining strategies~\cite{llada,dream,diffullama,fastdllm2,sdar,flare}, block sizes and sampling policies~\cite{llada2,llada21,mercury,seed}. Overlapping the work of adjacent blocks~\cite{b3} or distilling denoising steps~\cite{sdtt} can further shorten decoding. Across these designs, later blocks still depend on the prefix. Dual-stream training supplies it by passing a clean copy of each token through the projections and feed-forward layers~\cite{bd3lm,efficient-dlm}. Since block size and scoring rule affect comparisons of denoising quality~\cite{pretraining-gap}, we hold both fixed to study how much clean context later blocks need.

\paragraph{KV caches and recurrent memory.} The representation of history determines how much of a prefix fits in memory and what a later query can retrieve from it. With an explicit KV cache, storage per position can be reduced by sharing heads~\cite{transformer,gqa}, sharing projections across layers~\cite{cla,layer-condensed} or compressing the stored vectors~\cite{xkv,deepseek-v41}. One design shares final-layer KV for distant positions and mixes layerwise and final-layer KV for the preceding chunk~\cite{lastkv}. Each position remains individually addressable, so the cache grows with the prefix. Linear attention and recurrent models summarize the prefix in a fixed-size state~\cite{linear-transformer,fast-weights,retnet,rwkv}, for example through selective state updates or delta rules~\cite{mamba,mamba2,delta,gated-delta}. Hybrid architectures combine recurrence and attention~\cite{samba,hymba,minimax}, retaining token-level KV in selected layers or heads~\cite{kimi-linear,qwen35,nemotron3}. These representations also support blockwise denoising~\cite{diffumamba,flare,dqwen}. Confining a backward scan to the active block lets the decoder reuse a completed prefix state~\cite{partial-bidir,fixed-state}. Reusing KV across denoising steps~\cite{dkv-cache,flashblock,flash-dllm} or reading selected entries~\cite{herald,maskahead,stepdllm,duet} addresses the cost of accessing history. At a fixed KV budget, we test whether SelfBlock's longer reference prefix improves denoising on the same targets.

\paragraph{History from clean tokens and denoising states.} A block-causal mask determines which past positions a query can read. The same mask can expose different representations of those positions. During training, a clean prefix can be shared across noisy views~\cite{multimask}, distributed across devices~\cite{block-parallelism}, or reused to predict several noisy blocks in one update~\cite{multibd}. A separate context encoder can also supply the prefix states~\cite{diffusiongemma,encdec,twotower,orthrus}. Even in a single stream, each layer can read its own KV from earlier blocks~\cite{causal-diffusion}. One such decoder writes this KV by re-encoding each fully revealed block~\cite{causal-engine}. SelfBlock uses clean encoding for nearby blocks. For distant blocks, it shares KV from the final denoising pass. Either writer could supply a cache of the same size, but the local encoder sees fully observed tokens within a chunk, while the denoiser sees earlier chunks and may still see masks. Training on varied noise levels or sampled histories~\cite{self-forcing,diffusion-forcing,adaptive-bd,self-aligned-forcing}, conditioning on intermediate states~\cite{pumba,tdlm,orl} and matching objectives to the reveal policy~\cite{mixft,pbpo} all change the conditions under which a denoiser learns to predict. In SelfBlock, the denoiser builds distant history from masked reference text during training and from its own partially revealed blocks during generation.

\section{Method}

\subsection{Preliminaries}

Block diffusion generates a sequence \(x\) of \(T\) tokens one \(B\)-token block at a time, using bidirectional attention within each block. A cache chunk groups \(C/B\) consecutive blocks into a unit of \(C\) tokens for storing history, with \(B\mid C\mid T\). Each block \(x^{(r)}\) is generated conditional on the completed prefix \(x^{(<r)}\), giving \(p_\theta(x)=\prod_r p_\theta(x^{(r)}\mid x^{(<r)})\)~\cite{bd3lm}. In multi-head attention, each head of width \(d\) weights visible values by the softmax of the scaled query--key scores \(QK^\top/\sqrt d\)~\cite{transformer}.

Fix a target block \(y=x^{(r)}\), the history cache \(H\) before its first reveal, and the tokens \(y_O\) at positions \(O\) that remain observed. Let \(E\) contain the \(n>0\) remaining positions. Under the linear schedule \(\alpha_t=1-t\), each position in \(E\) is masked independently with probability \(t\), yielding the corrupted block \(Z_t\) and masked set \(M_t\). Consider the decoder that reveals \(E\) in uniformly random order and samples each token from the model's full softmax \(\pi_{\theta,i}\) over non-mask tokens. The conditional negative evidence lower bound (NELBO) \(J_H\) upper-bounds this decoder's negative log-likelihood for \(y_E\)~\cite{bd3lm,mdlm}.
\begin{align}
 -\log p_\theta(y_E\mid y_O,H)
 &\le J_H(y)
 =\int_0^1 \mathbb E_{Z_t}\!\left[
 \frac{1}{t}\sum_{i\in M_t}-\log\pi_{\theta,i}(y_i\mid Z_t,H)\right]\mathrm dt .
 \label{eq:conditional-nelbo}
\end{align}
If each cache \(H_r\) is determined by the clean prefix and no prompt tokens are fixed, summing Eq.~\eqref{eq:conditional-nelbo} over blocks gives the sequence bound \(-\log p_\theta(x)\le\sum_r J_{H_r}(x^{(r)})\) for this decoder. The factor \(1/t\) comes from the schedule weight \(-\alpha_t'/(1-\alpha_t)\). Training uses the same inverse-rate weighting, with each block slot assigned a stratum of a restricted mask-rate interval and its history built from masked reference text. Eq.~\eqref{eq:conditional-nelbo} averages over the full interval for a fixed cache.

SelfBlock changes which KV represent the prefix. To see how that choice affects denoising, compare \(H\) with an alternative cache \(\widetilde H\) at the same checkpoint, using the same target block, observed tokens and mask draws. Let \(\rho\) be the supremum of the absolute logit change over mask realizations, masked positions and non-mask tokens. For finite objectives, App.~\ref{app:theoretical-proofs} gives
\begin{align}
 |J_H(y)-J_{\widetilde H}(y)|&\le 2n\rho .
 \label{eq:uniform-history-bound}
\end{align}
At each masked position, the target logit and the log normalizer each change by at most \(\rho\), so the cross-entropy changes by at most \(2\rho\). Since \(\mathbb E[|M_t|]=nt\), the inverse-rate weight in Eq.~\eqref{eq:conditional-nelbo} gives the factor \(n\) after integration. For SelfBlock, we can replace nearby clean KV first and distant KV second, recomputing the reader after each swap. By the triangle inequality, the two uniform logit bounds add. App.~\ref{app:theoretical-proofs} also gives the fixed-query bound for a distant swap and a margin condition for preserving a greedy reveal.

\subsection{SelfBlock}
\label{sec:selfblock-method}

\begin{figure}[!htb]
\centering
\begin{minipage}{\linewidth}
\centering
\includegraphics[width=\linewidth,height=.42\textheight,keepaspectratio]{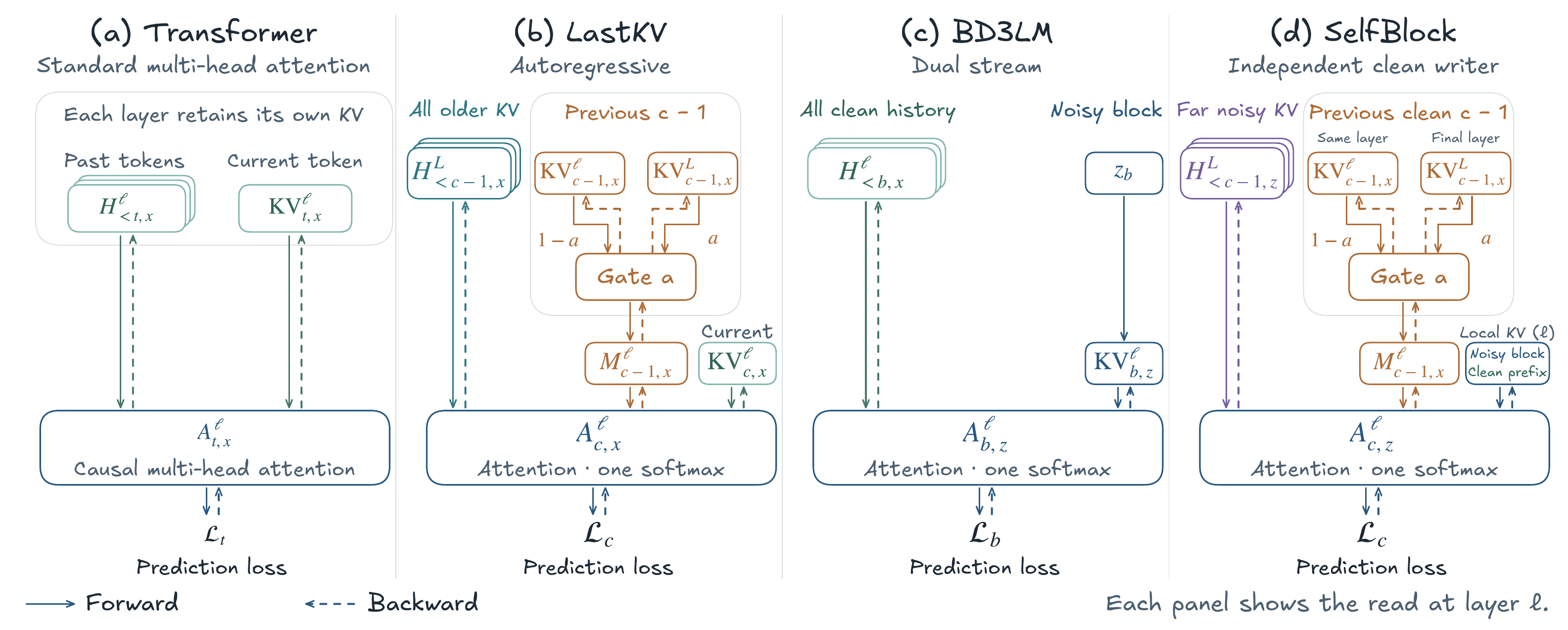}
\caption{Solid arrows show KV reads and dashed arrows trace gradients. In (d), Alg.~\ref{alg:selfblock-training} reads the \textcolor{kvNoisy}{noisy block \(N^\ell_{c,b}\)}, \textcolor{kvClean}{clean prefix \(R^\ell_{c,<b}\)}, \textcolor{kvNear}{gated preceding chunk \(G^\ell\)} and \textcolor{kvFarNoisy}{distant denoiser KV \(F\)}. The prediction loss backpropagates through both KV paths. Alg.~\ref{alg:selfblock-generation} refreshes clean KV at each block commit and appends the buffered final-pass KV to \(\mathcal H\) at each chunk boundary. In (b), \textcolor{kvFarAR}{teal denotes distant autoregressive KV}.}
\label{fig:architecture-comparison}
\medskip
\includegraphics[width=\linewidth,height=.42\textheight,keepaspectratio]{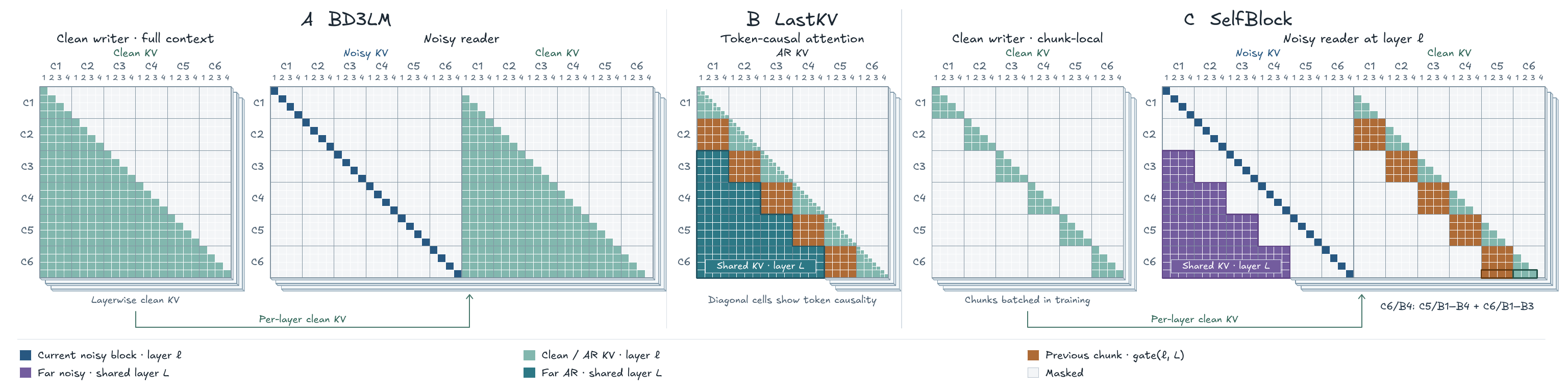}
\caption{Attention masks for BD3LM (A)~\cite{bd3lm}, LastKV (B, \textcolor{kvFarAR}{teal for distant autoregressive KV})~\cite{lastkv} and SelfBlock (C). Gray cells are masked. For C6/B4 (\(c=5,b=3\)), Alg.~\ref{alg:selfblock-training} reads, in the order of Eq.~\eqref{eq:selfblock-attention-kv}, \textcolor{kvFarNoisy}{shared noisy \(F\) from C1--C4}, \textcolor{kvNear}{gated clean \(G^\ell\) from all of C5}, \textcolor{kvNoisy}{noisy \(N^\ell_{c,b}\) from C6/B4} and \textcolor{kvClean}{clean \(R^\ell_{c,<b}\) from C6/B1--B3}. Both clean groups are visible when Alg.~\ref{alg:selfblock-generation} begins denoising B4. It writes B4's clean KV after commit.}
\label{fig:attention-masks}
\end{minipage}
\end{figure}

\paragraph{Architecture.}
Fig.~\ref{fig:architecture-comparison} traces KV reads in the forward pass and the corresponding gradient paths during training. In panel~(c), BD3LM concatenates clean KV from all preceding blocks at each layer, \(H_{<r,x}^{\ell}=\operatorname{Concat}_{j<r}(\mathrm{KV}_{j,x}^{\ell})\). In panel~(d), SelfBlock uses a clean writer for nearby context and shares the noisy reader's final-layer KV across layers for older chunks. The two paths share Transformer weights, embeddings and modulation. The writer encodes reference tokens during training and committed tokens during generation. During training, the loss on a later block backpropagates through both KV paths.

Fig.~\ref{fig:attention-masks} shows how the mask separates clean encoding from prediction. The writer attends bidirectionally within blocks and block-causally within chunks, so it can encode chunks in parallel. A block's clean KV becomes visible to the noisy reader only in later blocks.

Block \((c,b)\) has zero-based index \(r=c(C/B)+b\). Reader layer \(\ell\) projects \(Q^\ell_{c,b}\) and \(N^\ell_{c,b}\) from its noisy states. The writer supplies clean KV \(R_c^{1:L}=E_\theta^{\rm local}(x_c;\mathrm{pos}_c)\), where \(L\) denotes the final layer. Both paths apply rotary embeddings at the original token positions.

SelfBlock keeps layerwise clean KV for the preceding chunk so each head can mix same-layer and final-layer features at each token~\cite{lastkv}. Extending the gate to older chunks would require keeping their layerwise KV as well. Sharing final-layer KV there limits the layerwise history to one completed chunk. The gate \(a_{\ell h}=\sigma(\alpha_{\ell h})\) and value scale \(g_{\ell h}\) are shared across positions. We omit \(h\) on the tensors below.
\begin{align}
 \textcolor{kvNear}{K_{\rm near}^{\ell}}&=(1-a_{\ell h})K_{R,c-1}^{\ell}+a_{\ell h}K_{R,c-1}^{L}, \label{eq:selfblock-near-keys}\\
 \textcolor{kvNear}{V_{\rm near}^{\ell}}&=(1-a_{\ell h})V_{R,c-1}^{\ell}+a_{\ell h}g_{\ell h}V_{R,c-1}^{L}. \label{eq:selfblock-near-values}\\[2pt]
 (K^\ell_{c,b},V^\ell_{c,b})&=\big[\,
 \textcolor{kvFarNoisy}{\underbrace{(K^L_{N,<c-1},g_{\ell h}V^L_{N,<c-1})}_{\text{older chunks}}}\,;\,
 \textcolor{kvNear}{\underbrace{(K_{\rm near}^{\ell},V_{\rm near}^{\ell})}_{\text{preceding chunk}}}\,;\,
 \textcolor{kvNoisy}{\underbrace{N^\ell_{c,b}}_{\text{noisy block}}}\,;\,
 \textcolor{kvClean}{\underbrace{R^\ell_{c,<b}}_{\text{clean prefix}}}\,\big], \label{eq:selfblock-attention-kv}\\
 A_{c,b}^{\ell}&=\operatorname{softmax}\!\left(Q_{c,b}^{\ell}(K^\ell_{c,b})^\top/\sqrt d\right)V^\ell_{c,b}. \label{eq:selfblock-attention-forward}
\end{align}
Eqs.~\eqref{eq:selfblock-near-keys} and~\eqref{eq:selfblock-near-values} yield one KV pair per preceding-chunk token. The same \(g_{\ell h}\) scales distant final-layer values. Eq.~\eqref{eq:selfblock-attention-kv} concatenates keys and values along the token axis. For each query, Eq.~\eqref{eq:selfblock-attention-forward} normalizes scores over all visible keys in one softmax, so the four groups compete for weight in a single sum of values.

Pretrained runs inherit the gate parameters. At random initialization, \(a_{\ell h}=1/2\) and \(g_{\ell h}=1\). The distant cache \(N_c^L\) can encode earlier chunks, while the equally sized clean cache \(R_c^L\) sees only chunk \(c\).

Computing a full-context clean cache alongside the local one would require another pass. In both BD3LM and SelfBlock, the projections and MLP process \(2T\) positions per layer. App.~\ref{app:theoretical-proofs} counts the query--key pairs saved by chunk-local clean attention.

\begin{figure}[!t]
\centering
\begin{tabular}{@{}p{.476\linewidth}@{\hspace{.044\linewidth}}p{.476\linewidth}@{}}
\begin{minipage}[t]{\linewidth}
\vspace{0pt}
\begin{algorithm}[H]
\caption{SelfBlock training update}
\label{alg:selfblock-training}
\footnotesize
\algrenewcommand\algorithmicindent{.95em}
\begin{algorithmic}[1]
\Require Minibatch \(x\), parameters \(\theta\), sizes \(B,C\), mask law \(\Pi\)
\State Draw \(p\sim\Pi\) and mask \(x\) to obtain \(M_j\) and \(z\)
\Statex \textbf{Write clean KV}
\ForAll{chunks \(c\) in parallel}
    \State \(\textcolor{kvClean}{R_c^{1:L}}\gets E_\theta^{\rm local}(x_c;\mathrm{pos}_c)\)
\EndFor
\Statex \textbf{Read and write noisy KV}
\State \(\textcolor{kvFarNoisy}{\mathcal H}\gets\varnothing\) \Comment{shared noisy bank}
\For{\(c=0,\ldots,T/C-1\)}
    \State \(\textcolor{kvFarNoisy}{F}\gets\textcolor{kvFarNoisy}{\mathcal H}|_{k<c-1}\), \(\ U\gets\mathrm{Embed}(z_c)\)
    \For{layer \(\ell=1,\ldots,L\)}
        \State Project \(Q^\ell_c,\textcolor{kvNoisy}{N^\ell_c}\) from \(U\) at \(\mathrm{pos}_c\)
        \State \(\textcolor{kvNear}{G^\ell}\gets\mathrm{Gate}_\ell(\textcolor{kvClean}{R_{c-1}^{1:L}})\) if \(c>0\), else \(\varnothing\)
        \ForAll{blocks \(b\) in \(c\) in parallel}
            \State Read \(\textcolor{kvFarNoisy}{F},\textcolor{kvNear}{G^\ell},\textcolor{kvNoisy}{N^\ell_{c,b}},\textcolor{kvClean}{R^\ell_{c,<b}}\) by Eqs.~\eqref{eq:selfblock-attention-kv}--\eqref{eq:selfblock-attention-forward}
        \EndFor
        \State Update \(U\) with attention, residuals and the MLP
    \EndFor
    \ForAll{\((j,i)\) masked in chunk \(c\)}
        \State \(u_{j,i}\gets\mathrm{TokenHead}(U_{j,i-cC})\)
    \EndFor
    \State Append \(\textcolor{kvNoisy}{N^L_c}\) to \(\textcolor{kvFarNoisy}{\mathcal H}\) for later chunks
\EndFor
\State Update \(\theta\) via both KV paths using the gradient of Eq.~\eqref{eq:inverse-rate-masked-loss}
\end{algorithmic}
\end{algorithm}
\end{minipage}&
\begin{minipage}[t]{\linewidth}
\vspace{0pt}
\begin{algorithm}[H]
\caption{SelfBlock blockwise generation}
\label{alg:selfblock-generation}
\footnotesize
\algrenewcommand\algorithmicindent{.95em}
\begin{algorithmic}[1]
\Require Observed tokens, reveal policy, optional window \(W\)
\State \(\textcolor{kvFarNoisy}{\mathcal H},\textcolor{kvClean}{R_{\rm prev}}\gets\varnothing,\varnothing\) \Comment{noisy bank, clean chunk}
\For{each chunk \(c\) in order}
    \State \(\textcolor{kvNear}{G}\gets\mathrm{Gate}(\textcolor{kvClean}{R_{\rm prev}})\) by Eqs.~\eqref{eq:selfblock-near-keys}--\eqref{eq:selfblock-near-values}, or \(\varnothing\) if empty
    \State \(\textcolor{kvClean}{P},\textcolor{kvFarNoisy}{D}\gets\varnothing,\varnothing\) \Comment{clean prefix, noisy buffer}
    \For{block \(b=0,\ldots,C/B-1\)}
        \State \(\textcolor{kvFarNoisy}{F_b}\gets\) visible suffix of \(\textcolor{kvFarNoisy}{\mathcal H}|_{k<c-1}\)
        \State \(z_b\gets\) observed tokens and masked slots
        \Statex \hspace*{\dimexpr\algorithmicindent*2\relax}\textbf{Denoise the block}
        \Repeat
            \State \((u_b,\textcolor{kvNoisy}{N^L})\gets\mathrm{NoisyRead}(z_b;\textcolor{kvFarNoisy}{F_b},\textcolor{kvNear}{G},\textcolor{kvClean}{P})\)
            \If{any slot is masked}
                \State Reveal one masked token using logits \(u_b\)
            \EndIf
        \Until{all slots in \(z_b\) are observed}
        \Statex \hspace*{\dimexpr\algorithmicindent*2\relax}\textbf{Commit the block}
        \State \(x_b\gets z_b\), \(\ \textcolor{kvFarNoisy}{D}\gets[\textcolor{kvFarNoisy}{D};\textcolor{kvNoisy}{N^L}]\)
        \State \(\textcolor{kvClean}{R^{1:L}}\gets\mathrm{CleanWrite}(x_b;\textcolor{kvClean}{P})\)
        \State \(\textcolor{kvClean}{P}\gets[\textcolor{kvClean}{P};\textcolor{kvClean}{R^{1:L}}]\)
    \EndFor
    \State \(\textcolor{kvFarNoisy}{\mathcal H}\gets[\textcolor{kvFarNoisy}{\mathcal H};\textcolor{kvFarNoisy}{D}]\), \(\ \textcolor{kvClean}{R_{\rm prev}}\gets \textcolor{kvClean}{P}\)
    \State For a rolling window, retain the last \(W\) positions of \(\textcolor{kvFarNoisy}{\mathcal H}\)
\EndFor
\State \Return the committed tokens\vphantom{\(\nabla_\theta\mathcal L_{\rm train}\)}
\end{algorithmic}
\end{algorithm}
\end{minipage}\\
\end{tabular}
\end{figure}

\paragraph{Training.}
Alg.~\ref{alg:selfblock-training} encodes clean chunks in parallel and reads noisy chunks in order with a constant time embedding. The mask schedule \(\Pi\) assigns equal-width strata of \([0.001,1]\) to block slots in sequence-major order within a logical mask batch. Block \(r\) of sequence \(j\) draws its rate \(p_{j,r}\) uniformly from its stratum, then masks eligible positions independently. Each sequence's first token stays visible. Let \(M_j\) index masked positions and \(r(i)=\lfloor i/B\rfloor\). For masked block \(z_j^{(r)}\) and visible history \(H_{j,r}\), the final reader states give token probabilities \(\pi_{\theta,i}\) over the non-mask vocabulary. We minimize
\begin{align}
 \mathcal L_{\rm train}
 &= \frac{1}{|\mathcal B|T}\sum_{j\in\mathcal B}\sum_{i\in M_j}
 \frac{-\log\pi_{\theta,i}\!\left(x_{j,i}\mid z_j^{(r(i))},H_{j,r(i)}\right)}{p_{j,r(i)}} .
 \label{eq:inverse-rate-masked-loss}
\end{align}
Weighting by \(1/p_{j,r(i)}\) compensates for the probability that position \(i\) is scored. Training normalizes by all \(|\mathcal B|T\) positions. Validation uses the \(|\mathcal B|(T-1)\) eligible positions. Eq.~\eqref{eq:inverse-rate-masked-loss} uses the weighting of Eq.~\eqref{eq:conditional-nelbo} with a restricted rate schedule and histories built from masked reference text. The likelihood bound in Eq.~\eqref{eq:conditional-nelbo} assumes a fixed cache and the full rate interval.

\paragraph{Generation.}
In Alg.~\ref{alg:selfblock-generation}, our sampler keeps BOS visible and draws tokens from the reader logits with top-\(p=0.9\), revealing masked positions in uniformly random order within each block. We buffer the final-layer KV computed before the last reveal. Fully observed prompt blocks take one reader pass. At commit, the writer encodes the block once to extend the clean prefix. Stopping and resampling follow commit. Chunk \(c+1\) reads clean KV from \(c\), and later chunks read its buffered noisy KV. For \(c>0\), a rolling window \(W\ge 2C\) with \(B\mid W\) leaves at most \(W-C-(b+1)B\) distant positions for block \(b\).

\clearpage

\section{Experiments}
\label{sec:experiments}

We compare SelfBlock with a dual-stream baseline at equal context lengths and equal KV budgets. The second comparison tests whether retaining more history helps SelfBlock predict later blocks.

\subsection{Experimental setup}

\noindent\textbf{Data.}\enspace
We tokenize OpenWebText~\cite{openwebtext} with GPT-2 and hold out the final 100k documents for validation.

\noindent\textbf{Models and training.}\enspace
We compare dual-stream BD3LM~\cite{bd3lm} and SelfBlock at training lengths of 1,024, 2,048 and 4,096 tokens. Both use a 170M-parameter diffusion Transformer with 12 layers, width 768, 12 heads, feed-forward width 3,072 and 16-token blocks. SelfBlock uses 128-token chunks. At length 1,024 we also compare SelfBlock and SelfBlock (clean) from a shared LastKV checkpoint~\cite{lastkv} to test the effect of history conditioning. The control writes distant KV from clean tokens. Each pair uses one seed and 5,000 AdamW updates at 524,288 reference tokens per update (2.621B per model), with a peak learning rate of \(3\times10^{-4}\).

\noindent\textbf{Evaluation and metrics.}\enspace
We use non-overlapping 1,024-token validation sequences with the first token visible. We draw a stratified mask rate \(p\) per block and mask eligible tokens independently with probability \(p\). All checkpoints use identical masks. Each model scores the masked reference tokens under its own history. We weight their negative log probabilities by \(1/p\) and normalize by the eligible token count (1,023 per sequence) for loss in nats per token (Eq.~\eqref{eq:inverse-rate-masked-loss}). We evaluate EMA weights every 500 updates (1,000 for the clean-history control) and exponentiate final loss per zero-shot corpus. For fixed-length top-\(p=0.9\) samples, we report the entropy-filter pass rate and GPT-2 Large perplexity on each model's first 300 accepted samples. We measure peak training memory through backpropagation and count committed BF16 inference KV bytes.

\subsection{Context length and cache budget}

\begin{figure}[htbp]
\centering
\includegraphics[width=\linewidth]{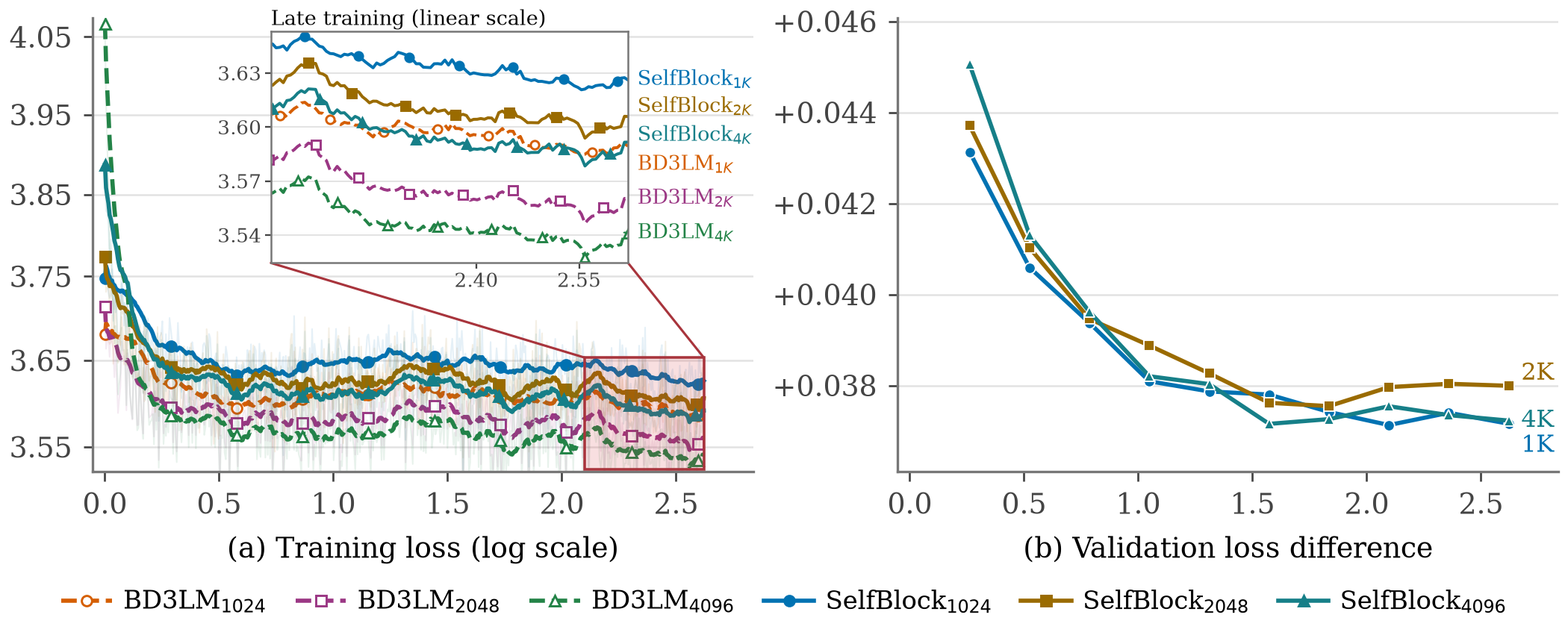}
\caption{OpenWebText training and validation. The horizontal axes show billions of tokens after pretraining. Subscripts denote training sequence length. (a) Training loss declines for both models. The panel shows logged losses and 20-record trailing means on a log scale, with the final interval enlarged on a linear scale. (b) SelfBlock's weighted loss minus the baseline's at paired EMA checkpoints on identical 1K validation packs and masks. The gap narrows early and settles at \(0.037\)--\(0.038\) nats per eligible token across the three training lengths.}
\label{fig:owt-validation}
\end{figure}

\paragraph{Denoising at matched context lengths.}
\label{sec:owt-recipe-comparison}
\label{sec:cross-corpus-benchmarks}
On the common 1K validation window, the dual-stream baseline has lower denoising loss at every paired checkpoint (Fig.~\ref{fig:owt-validation}). The gap is larger when the holdout is repacked at the respective 2K and 4K training lengths. The baseline also scores lower on all seven zero-shot corpora~\cite{bd3lm} (Table~\ref{tab:owt-benchmarks}). These results compare complete training recipes with different pretrained initializations. At the same prefix length, the theoretical persistent KV storage is lower for SelfBlock (Table~\ref{tab:owt-benchmarks}). We next compare denoising at equal KV budgets.

\begin{table}[H]
\centering\footnotesize
\setlength{\tabcolsep}{3pt}
\renewcommand{\arraystretch}{1.12}
\caption{Held-out denoising and theoretical memory. Scores are exponentiated weighted losses on 1K sequences. Memory is in MiB per sequence at each training length. Lower scores are better (\(\downarrow\)). \(\Delta\) gives change from baseline (\%).}
\label{tab:owt-benchmarks}
\begin{tabularx}{\linewidth}{@{}>{\raggedright\arraybackslash}Xrrr@{\hspace{.75em}}rrr@{\hspace{.75em}}rrr@{}}
\toprule
 & \multicolumn{3}{c}{Training length 1,024} & \multicolumn{3}{c}{Training length 2,048} & \multicolumn{3}{c}{Training length 4,096} \\
\midrule
Corpus & BD3LM \(\downarrow\) & SelfBlock \(\downarrow\) & \(\Delta\) & BD3LM \(\downarrow\) & SelfBlock \(\downarrow\) & \(\Delta\) & BD3LM \(\downarrow\) & SelfBlock \(\downarrow\) & \(\Delta\) \\
\midrule
Penn Treebank & 146.50 & 150.42 & +2.7\% & 146.64 & 151.51 & +3.3\% & 146.96 & 151.49 & +3.1\% \\
WikiText-103 & 49.81 & 52.56 & +5.5\% & 49.62 & 52.72 & +6.2\% & 49.69 & 52.86 & +6.4\% \\
LM1B & 89.80 & 90.62 & +0.9\% & 90.44 & 91.40 & +1.1\% & 90.78 & 91.60 & +0.9\% \\
LAMBADA & 66.84 & 69.21 & +3.5\% & 67.47 & 68.98 & +2.3\% & 67.09 & 68.84 & +2.6\% \\
AG News & 114.57 & 123.13 & +7.5\% & 115.29 & 123.26 & +6.9\% & 115.65 & 123.42 & +6.7\% \\
PubMed & 65.45 & 74.29 & +13.5\% & 65.41 & 74.18 & +13.4\% & 64.94 & 73.29 & +12.9\% \\
arXiv & 55.55 & 62.11 & +11.8\% & 55.27 & 62.38 & +12.9\% & 55.18 & 61.97 & +12.3\% \\
\midrule
Forward activations & 873 & 621 & \(-28.9\%\) & 2,898 & 1,818 & \(-37.3\%\) & 10,404 & 5,940 & \(-42.9\%\) \\
Persistent inference KV & 36.00 & 7.50 & \(-79.2\%\) & 72.00 & 10.50 & \(-85.4\%\) & 144.00 & 16.50 & \(-88.5\%\) \\
\bottomrule
\end{tabularx}
\end{table}

\begin{figure}[!htb]
\centering
\includegraphics[width=\linewidth]{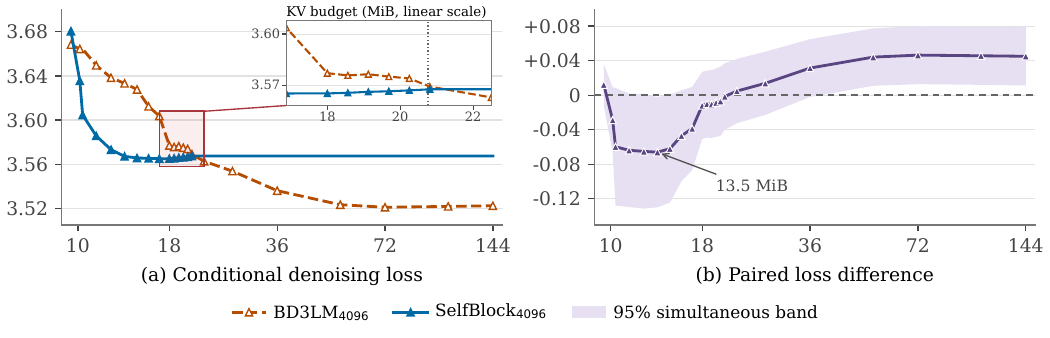}
\caption{Reference-conditioned denoising under fixed KV budgets. (a) Mean denoising loss. Markers indicate changes in context length. The dotted line marks the budget at which SelfBlock's full window fits. (b) SelfBlock's loss minus the baseline's, with a simultaneous 95\% confidence band.}
\label{fig:owt-kv-budget}
\end{figure}

\paragraph{Denoising under a fixed cache budget.}
For each target KV budget, we evaluate both models at the longest context each can retain. SelfBlock achieves lower denoising loss at one tight budget, where it retains over four times as much history as the dual-stream baseline. The simultaneous 95\% band favors SelfBlock at that budget, favors the baseline at the four largest budgets and includes zero elsewhere (Fig.~\ref{fig:owt-kv-budget}). We use 4K-trained checkpoints and block-aligned windows sized so BF16 KV fits after every block commit. Both decoders commit reference tokens, and SelfBlock writes distant KV with one mask remaining. We score identical target blocks along shared random reveal orders, sampling one mask count per quartile to estimate \(J_H(y)/B\) from masked-token cross-entropy. Once SelfBlock's full window fits, only the baseline can retain more history as the budget grows. With the checkpoint and target blocks fixed, shortening SelfBlock's prefix raises loss by 0.0395 nats per scored token (paired 95\% CI \([0.0239,0.0565]\)). The increase holds across mask-count strata. Truncation limits the context used to encode earlier tokens and the positions later queries can read.

\subsection{Context, generation and memory}

\paragraph{Prefix encoding and prediction.}
\label{sec:owt-shared-pretrain}
\label{sec:empirical-kv-swaps}
From the same pretrained checkpoint and under matched training settings, SelfBlock (clean) has lower validation loss at every paired checkpoint. The variants differ in how they encode distant chunks and in the context available to the clean encoder. In a greedy-decoding replay, we fix the committed tokens and masked block and replace either the nearby clean states or the distant final-layer states with those from a full-prefix clean encoder. The nearby replacement changes the selected position or token more often (22\% versus 5\%).

\paragraph{Reference scoring and free generation.}
For the 1K-trained pair, SelfBlock has a higher conditional NELBO on reference continuations, measured in nats per eligible token (Table~\ref{tab:generation-quality}, Eq.~\eqref{eq:sequence-reveal-bound}). The paired 95\% bootstrap interval for the difference excludes zero. The exact likelihood ordering also depends on bound tightness. With paired first-hitting sampling~\cite{bd3lm}, a 1K decoder window and a 4K cap, mean output lengths are similar. SelfBlock stops more often at EOS and less often for low entropy. With a 1K decoder window, the baseline has lower GPT-2 Large perplexity at every tested output length among samples that pass the entropy filter. For 4K outputs the ranking reverses at a 4K decoder window, where pass rates differ sharply. The scorer uses a fixed 1K window. Table~\ref{tab:generation-quality} reports \(\Delta\) as SelfBlock minus baseline before rounding. Neither 4K-trained model answers the long-context BABILong QA1 questions correctly~\cite{babilong}. The supporting-fact cloze changes the context, prompt and scoring together, leaving distance effects unresolved.

\begin{table}[H]
\begin{minipage}[t]{.50\linewidth}
\vspace{0pt}
\captionsetup{position=top,skip=4pt}
\caption{Denoising, generation and rolling KV storage.}
\label{tab:generation-quality}
\centering\small
\setlength{\tabcolsep}{2.5pt}
\renewcommand{\arraystretch}{1.0}
\setlength{\aboverulesep}{.35ex}
\setlength{\belowrulesep}{.45ex}
\begin{tabularx}{\linewidth}{@{}>{\raggedright\arraybackslash}Xrrr@{}}
\toprule
Metric & BD3LM & SelfBlock & \(\Delta\) \\
\midrule
Conditional NELBO \(\downarrow\) & 3.5340 & 3.5554 & \(+0.0214\) \\
\midrule
Median output length & 784.0 & 839.5 & \\
Mean output length & 1,111.0 & 1,111.7 & \\
EOS stops & 90.2\% & 94.8\% & \\
Low-entropy stops \(\downarrow\) & 6.6\% & 2.2\% & \\
Cap reached & 3.2\% & 3.0\% & \\
\midrule
\multicolumn{4}{@{}l}{\emph{Gen.\ PPL \(\downarrow\) (output / decoder window)}}\\
1,024 / 1,024 & 42.98 & 44.37 & \(+1.40\) \\
2,048 / 1,024 & 39.43 & 41.81 & \(+2.37\) \\
4,096 / 1,024 & 38.23 & 39.56 & \(+1.32\) \\
4,096 / 4,096 & 67.78 & 48.89 & \(-18.90\) \\
\midrule
Filter pass, 4K / 1K & 83.6\% & 89.8\% & \\
Filter pass, 4K / 4K & 1.7\% & 91.7\% & \\
\midrule
Rolling KV (MiB) \(\downarrow\) & 35.44 & 7.50 & \(-27.94\) \\
\bottomrule
\end{tabularx}
\end{minipage}\hfill
\begin{minipage}[t]{.48\linewidth}
\vspace{0pt}
\captionsetup{position=top,skip=4pt}
\captionof{figure}{Memory savings over the dual-stream baseline. The curves show modeled forward storage, measured training peaks and committed inference KV.}
\label{fig:owt-memory}
\centering
\includegraphics[width=\linewidth,trim=0 6bp 0 2bp,clip]{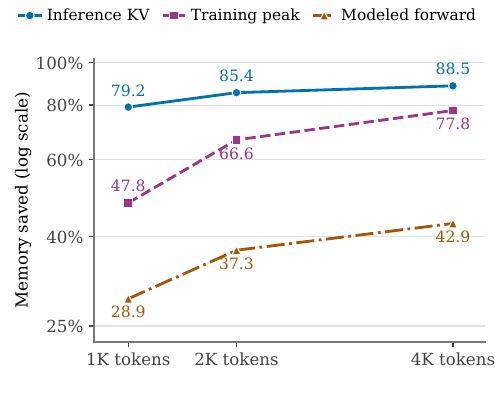}
\end{minipage}
\end{table}

\paragraph{Training memory and retained context.}
\label{sec:measured-memory}
SelfBlock lowers peak training memory at every tested length because chunk-local clean attention saves smaller tensors for backpropagation (Fig.~\ref{fig:owt-memory}). The matched BF16 profiles use explicit attention, count model weights and exclude optimizer state. During decoding, sharing distant KV across layers reduces cache storage for the same prefix. On a separate held-out sample, the dual-stream baseline has lower denoising loss when the two models read the same short prefix. At the tight cache budget in Fig.~\ref{fig:owt-kv-budget}, SelfBlock can retain a longer prefix and has lower denoising loss.

\FloatBarrier
\Needspace{8\baselineskip}

\section{Conclusion and Limitations}

SelfBlock uses chunk-local clean encoding for nearby context and shares final-layer denoiser states across layers for distant context. This design lowers peak training memory in matched profiles and reduces persistent inference KV storage. The dual-stream baseline achieves lower denoising loss at equal prefix lengths and at the largest tested cache budgets. At a tight budget, SelfBlock retains a longer reference prefix and achieves lower loss, a result we replicate on a separate held-out sample. Shortening the prefix also raises SelfBlock's loss with model weights and prediction targets fixed.

Our training study covers one model size and one seed per pair. The main comparison starts from different pretrained weights. How the trade-off between denoising quality and memory changes with larger models and longer training remains open. The fixed-budget evaluation uses reference prefixes, and generative perplexity reflects the continuations that pass the entropy filter. Our decoding implementations received limited kernel tuning. Exploratory tests with fused cache reads and split-KV showed that throughput depends on the attention kernel and request concurrency. Establishing how the smaller cache affects end-to-end latency and throughput requires comparably tuned implementations evaluated under matched workloads.

\FloatBarrier
\clearpage
\bibliographystyle{colm2026_conference}
\bibliography{references}

\clearpage
\appendix
\counterwithin{figure}{section}
\section{KV Cache Substitution and Memory Costs}
\label{app:theoretical-proofs}

\paragraph{Conditional objective.}
Fix a block \(x\), its observed positions, and the cache \(H\) before its first reveal. In Alg.~\ref{alg:selfblock-training}, induction over writer layers restricts clean states to blocks up to their own within a chunk. The reader sees clean states only from strictly earlier blocks. Its logits therefore remain invariant to current or future clean targets when masked inputs and earlier inputs are fixed.

Let \(O\) denote the observed positions and their values, including any fixed first token. Give the \(n>0\) remaining positions independent uniform thresholds \(U_i\), independent of the fixed cache \(H\). Reveal in decreasing threshold order, sampling each token from its full softmax. For a given \(U\), let \(P_U\) be the product of the model probabilities of the target tokens just before their reveals along the path to \(x\). Then
\[
 -\log p_\theta(x_{\rm elig}\mid O,H)
 =-\log\mathbb E_U P_U \le \mathbb E_U[-\log P_U]=J_H(x).
\]
Jensen's inequality for \(-\log\) gives the bound~\cite[Sec.~3.1.8]{boyd2004convex}. For the equality, conditioning on \(U_i=t\) preserves independence of the other thresholds, giving the law of \(Z_t\) conditional on \(i\in M_t=\{j:U_j\le t\}\). Since \(\Pr(i\in M_t)=t\), integrating and summing gives Eq.~\eqref{eq:conditional-nelbo}, the fixed-cache specialization of the masked block objective~\cite[Eq.~8]{bd3lm} based on masked diffusion~\cite{mdlm}. At a uniformly chosen reveal rank, the number of remaining masks is uniform on \(1,\ldots,n\). Given their positions, each is equally likely to be revealed next. Hence \(J_H(x)/n\) also equals the expected mean cross-entropy on the remaining masked positions.

For a fixed-length sequence, condition on the first token \(x_0\) and write \(x_{>0}\) for the remaining tokens. Let \(U\) collect the independent uniform reveal orders of all blocks. Along the path to the reference sequence, let \(P_U(x)\) be the product of its token probabilities, updating each cache from the revealed reference tokens and preceding orders. Marginalizing over the orders and applying Jensen gives
\begin{align}
 -\log p_\theta(x_{>0}\mid x_0)
 &= -\log \mathbb E_U[P_U(x)] \le \mathbb E_U[-\log P_U(x)] .
 \label{eq:sequence-reveal-bound}
\end{align}
For a block with \(m\) eligible positions, let \(\ell_k\) be the cross-entropy at reveal rank \(k\) along that path. For an independent uniform rank \(K\in\{1,\ldots,m\}\), \(\mathbb E_K[m\ell_K\mid U]=\sum_{k=1}^m\ell_k\). Sampling one rank per block therefore estimates the right-hand side even when later caches depend on earlier reveal orders.

\paragraph{Sensitivity to a cache substitution.}
Evaluate the same checkpoint on the same masked block with histories \(H\) and \(\widetilde H\). At position \(i\), write \(\delta_i=u_{\widetilde H,i}-u_{H,i}\) for the change in logits on the non-mask vocabulary, and let \(\pi_i\) be the softmax under \(H\). For target \(y=x_i\), the change in cross-entropy is \(\log\sum_v\pi_i(v)e^{\delta_{i,v}}-\delta_{i,y}\). The logarithm lies between the smallest and largest entries of \(\delta_i\). Hence the absolute change is at most their difference, \(\operatorname{osc}(\delta_i)\). A common shift of all logits cancels exactly. Integrating this bound over the mask draws gives the following per-token inequality whenever both objectives are finite:
\begin{equation}
\frac{|J_{\widetilde H}(x)-J_H(x)|}{n}
\le \frac{1}{n}\int_0^1 \mathbb E\!\left[
  \frac{1}{t}\sum_{i\in M_t}\operatorname{osc}(\delta_i)\right]\mathrm dt .
\label{eq:elbo-history-perturbation}
\end{equation}
The integral weights the errors where the objective scores tokens. If \(\|\delta_i\|_\infty\le\rho\) throughout the mask law, then \(\operatorname{osc}(\delta_i)\le2\rho\) and \(\mathbb E|M_t|=nt\), giving Eq.~\eqref{eq:uniform-history-bound}. Substituting the clean cache first and the far cache second, with a full forward after each substitution, gives \(\rho\le\rho_{\rm clean}+\rho_{\rm far}\) by the triangle inequality.

\paragraph{Substituting the shared final-layer KV.}
Consider a single attention head at a fixed layer input, with identical query \(q\), visible positions and effective KV outside the set \(F\) of distant tokens. When \(F\) is empty the two readouts agree. Otherwise, interpolate the effective far KV linearly between the two caches, after the head's value scaling. Let \(\epsilon_K,\epsilon_V\) be the largest far key and value changes in Euclidean norm, \(V_*\) the largest value norm at either endpoint over all visible tokens, and \(a_*\) the larger of the two endpoint attention masses on \(F\). For head width \(d\), the change of its readout satisfies
\begin{equation}
 \|A(1)-A(0)\|_2
 \le a_*\left(\epsilon_V+
                  2 V_*\,\|q\|_2\,\epsilon_K/\sqrt d\right).
 \label{eq:far-readout}
\end{equation}
With \(p_j=\operatorname{softmax}(u)_j\) and \(u_j=q^\top k_j/\sqrt d\), the softmax Jacobian~\cite[Prop.~2]{gao2017softmax} gives \(A'=\sum_{j\in F}p_j[v'_j+(v_j-A)u'_j]\). Both \(v_j\) and \(A\) have norm at most \(V_*\). The far normalizer \(\sum_{j\in F}e^{u_j}\) is convex along the segment. The complementary normalizer is constant, so the far mass is at most \(a_*\). Integration gives the bound.

For SelfBlock's measured far-only swap, let \((\bar K^L_j,\bar V^L_j)\) be the full-prefix clean writer's final-layer projections at distant position \(j\) on the same committed tokens. At reader head \((\ell,h)\), the substitutions in Eq.~\eqref{eq:far-readout} have sizes
\[
 \epsilon_K=\max_{j\in F}\|K^L_{N,j}-\bar K^L_j\|_2,\qquad
 \epsilon_V=|g_{\ell h}|\max_{j\in F}\|V^L_{N,j}-\bar V^L_j\|_2 .
\]
Reader layers share the stored pair but can differ in query, distant attention mass and value scale. For a layerwise clean reference, use its keys and effective values at layer \(\ell\).

The independent writer produces identical clean states for fixed chunk inputs, positions, parameters and randomness. For the full reader, identical embeddings give \(e_0=0\). Evaluating the reference layer at the perturbed input gives \(e_\ell\le K_\ell e_{\ell-1}+b_\ell\), where \(e_\ell\) is hidden-state error, \(K_\ell\) bounds reference-layer sensitivity between inputs and \(b_\ell\) bounds the layer's cache substitution at the perturbed input in the same norm. A logit bound also needs the output map's sensitivity. The bound gives no ordering of source layers. With \(u(h)=(h_1,0)\) and \(v(h)=h_2\), states \((r,0)\) and \((r,a)\) give identical logits and vanishing first-class loss as \(r\to\infty\), while their values differ by any \(a\).

\paragraph{Greedy reveal.}
At one unit-temperature greedy update, let \(\rho_s\) be the largest measured absolute logit change over eligible positions and non-mask tokens. Let \(\beta_s\) be the reference winner's top-two logit gap and \(\gamma_s\) the gap between the two highest reference confidences \(c_i=\max_v\operatorname{softmax}(u_i)_v\), with \(\gamma_s=\infty\) for one candidate. In exact arithmetic, a sufficient condition for the same position and token is
\begin{equation}
 \beta_s>2\rho_s,\qquad \gamma_s>\rho_s .
 \label{eq:greedy-margin-conditions}
\end{equation}
The token gap changes by at most \(2\rho_s\). For each softmax coordinate \(p_v\), its logit gradient has \(1\)-norm \(2p_v(1-p_v)\le1/2\), so each position's maximum probability changes by at most \(\rho_s/2\), the \(\ell_\infty\) case of the softmax Lipschitz bound~\cite[Thm.~1]{nair2025softmax}. Starting from the same prefix, induction gives identical deterministic greedy reveals if the test passes at each common reveal history, with each policy updating its own cache. On the 4,096 fixed states in Section~\ref{sec:empirical-kv-swaps}, Eq.~\eqref{eq:greedy-margin-conditions} certifies 122 nearby swaps and 262 distant swaps. Direct comparison confirmed the same greedy position and token in every certified case. A failed margin check leaves the decision undetermined by the bound.

\paragraph{Resource counts.}
For \(B\mid C\mid T\), reader block \(k\) (one-based) has \(kB^2\) visible pairs per head and layer. BD3LM sums over \(T/B\) blocks twice. SelfBlock restarts the clean count every \(C/B\) blocks:
\begin{align}
 P_{\mathrm{BD3LM}} &= T(T+B), \label{eq:bd3lm-attention-pairs}\\
 P_{\mathrm{SelfBlock}} &= T(T+B)/2+T(C+B)/2 . \label{eq:independent-writer-attention-pairs}
\end{align}
SelfBlock removes \(T(T-C)/2\) clean-writer pairs. Table~\ref{tab:owt-benchmarks} counts BF16 QKV, attention outputs and expanded FFN activations over \(2T\) positions, plus one FP32 probability per visible pair. For batch size \(m\), \(L\) layers, \(h\) heads, model width \(D\) and FFN width \(F_{\rm ff}\), the volume is
\begin{equation}
 M_{\mathrm{fwd},A}=mL[\,4T(4D+F_{\rm ff})+4hP_A\,]\quad\text{bytes}.
 \label{eq:training-forward-volume}
\end{equation}
Peak allocation depends on the kernel and tensor lifetimes~\cite{flashattention}.

At a chunk boundary before truncation, the shared prefix length \(T_h\) is a positive multiple of \(C\). A batched KV pair costs \(b_{\rm KV}=2smd_{\rm KV}\) bytes for total KV head width \(d_{\rm KV}\) and \(s\) bytes per element. BD3LM stores \(LT_h\) pairs per sequence. SelfBlock stores \(T_h\) shared noisy pairs and \(LC\) clean pairs for the preceding chunk.
\begin{align}
 M_{\rm BD3LM}&=b_{\rm KV}LT_h, \label{eq:layerwise-kv-capacity}\\
 M_{\rm SelfBlock}&=b_{\rm KV}(T_h+LC). \label{eq:near-dual-kv-capacity}
\end{align}
SelfBlock's storage relative to BD3LM is \(1/L+C/T_h\), tending to \(1/L\) at fixed \(C\). For \(L>1\), it saves KV when \(T_h>LC/(L-1)\). Clean and noisy KV cost the same at fixed shape and precision.

\clearpage
\section{PyTorch reference implementation}
\label{app:pytorch-training}

\begingroup
\definecolor{sbCodeKeyword}{HTML}{354B67}
\definecolor{sbCodeClean}{HTML}{2F7054}
\definecolor{sbCodeNoisy}{HTML}{216A9A}
\definecolor{sbCodeHistory}{HTML}{82558A}
\lstset{
  language=Python,
  basicstyle=\ttfamily\small,
  keywordstyle=\color{sbCodeKeyword},
  stringstyle=\color{black!65},
  emph={[1]x,clean,clean_k,clean_v,clean_prefix,R,top_k,top_v,previous_clean,gated,prefix},
  emphstyle={[1]\color{sbCodeClean}},
  emph={[2]z,state,local_noisy,terminal},
  emphstyle={[2]\color{sbCodeNoisy}},
  emph={[3]H,history,old_k,old_v,far,older,pending},
  emphstyle={[3]\color{sbCodeHistory}},
  columns=fullflexible,
  keepspaces=true,
  showstringspaces=false,
  breaklines=true,
  numbers=left,
  firstnumber=1,
  numberstyle=\scriptsize\color{black!55},
  xleftmargin=1.6em,
  commentstyle=\color{black!55},
  captionpos=t,
}
\begin{lstlisting}[
  firstline=8,
  lastline=12,
  belowskip=0pt,
  caption={Scaled dot-product attention and the layer's per-head gate for the preceding clean chunk.},
  label={lst:selfblock-attention}
]
def attend(q, k, v, visible=None):
    scores = (q @ k.transpose(-2, -1)) / q.size(-1)**0.5
    if visible is not None:
        scores = scores.masked_fill(~visible, -torch.inf)
    return scores.float().softmax(-1).to(q.dtype) @ v
\end{lstlisting}
\begin{lstlisting}[
  firstline=56,
  lastline=61,
  gobble=4,
  firstnumber=6,
  aboveskip=3pt,
]
    def gate_near(self, current, top):
        k, v = current
        top_k, top_v = top
        a = self.gate.sigmoid()[None, :, None, None]
        g = self.value_scale[None, :, None, None]
        return (1 - a) * k + a * top_k, (1 - a) * v + a * g * top_v
\end{lstlisting}
\begin{lstlisting}[
  firstline=75,
  lastline=114,
  gobble=4,
  caption={SelfBlock's training forward pass. Clean KV is green, noisy states are blue, and distant shared KV is purple. The reference uses learned absolute positions and omits timestep modulation.},
  label={lst:selfblock-training}
]
    def forward(self, x, z, block, chunk, masked=None):
        batch, length = x.shape
        if block <= 0 or chunk <= 0 or chunk % block or length % chunk:
            raise ValueError("Require block | chunk | sequence length.")
        chunks = length // chunk
        pos = self.position(torch.arange(length, device=x.device))
        # Independent clean chunks; bidirectional within each block.
        clean = (self.embed(x) + pos).reshape(batch * chunks, chunk, -1)
        block_id = torch.arange(chunk, device=x.device) // block
        visible = block_id[:, None] >= block_id[None, :]
        R = []
        for layer in self.layers:
            q, k, v = layer.project(clean)
            R.append(tuple(t.unflatten(0, (batch, chunks)) for t in (k, v)))
            clean = layer.finish(clean, attend(q, k, v, visible))
        H, outputs = [], []
        # Read far history, gated near chunk, noisy block, clean prefix.
        for c, state in enumerate((self.embed(z) + pos).split(chunk, dim=1)):
            for layer, (clean_k, clean_v) in zip(self.layers, R):
                q, k, v = layer.project(state)
                g = layer.value_scale[None, :, None, None]
                history = [(old_k, g * old_v) for old_k, old_v in H[:-1]]
                if c > 0:
                    top_k, top_v = R[-1]
                    previous = (clean_k[:, c - 1], clean_v[:, c - 1])
                    top = (top_k[:, c - 1], top_v[:, c - 1])
                    history.append(layer.gate_near(previous, top))
                reads = []
                for start in range(0, chunk, block):
                    active = slice(start, start + block)
                    local_noisy = (k[:, :, active], v[:, :, active])
                    clean_prefix = (clean_k[:, c, :, :start], clean_v[:, c, :, :start])
                    keys, values = zip(*history, local_noisy, clean_prefix)
                    reads.append(attend(q[:, :, active], torch.cat(keys, dim=2),
                                        torch.cat(values, dim=2)))
                state = layer.finish(state, torch.cat(reads, dim=2))
            H.append((k, v))  # Final-layer projections; retain gradients.
            outputs.append(state)
        hidden = torch.cat(outputs, dim=1)
        return self.head(hidden if masked is None else hidden[masked])
\end{lstlisting}
\clearpage
\begin{lstlisting}[
  firstline=153,
  lastline=175,
  gobble=8,
  caption={Fixed-length block diffusion generation. The prompt stays visible and the remaining positions start masked. Each block saves its last pre-reveal noisy KV and then writes clean KV from the sampled tokens. At each chunk boundary, the decoder updates the shared history and rotates the clean prefix into the near cache.},
  label={lst:selfblock-generation}
]
        H, previous_clean = None, None
        for start in range(0, length, chunk):
            prefix, pending = empty, []
            gated = empty if previous_clean is None else [
                layer.gate_near(kv, previous_clean[-1])
                for layer, kv in zip(self.layers, previous_clean)]
            older = None if start < 2 * chunk else tuple(t[..., :-chunk, :] for t in H)
            for i in range(start, min(start + chunk, length), block):
                limit = None if window is None else window - chunk - (i - start + block)
                far = suffix_kv(older, limit)
                z, pos = tokens[:, i:i + block], positions[i:i + block]
                masked = (z[0] == self.mask_id).nonzero(as_tuple=True)[0]
                order = torch.randperm(masked.numel(), device=device, generator=generator)
                # A fully observed block still writes one terminal noisy KV pair.
                for slot in masked[order].tolist() or [None]:
                    logits, terminal = self._noisy_read(z, pos, far, gated, prefix)
                    if slot is not None:
                        z[0, slot] = sample_token(logits[0, slot], top_p, generator)
                pending.append(terminal)  # From just before the last reveal.
                prefix = self._commit_clean(z, pos, prefix)
            H = suffix_kv(concat_kv(H, *pending), window)
            previous_clean = prefix
        return tokens[0]
\end{lstlisting}
\endgroup
\clearpage

\end{document}